\documentclass{article}

\usepackage{iclr2027_conference,times}

\usepackage{graphicx}
\usepackage{amsmath,amssymb}
\usepackage{booktabs}
\usepackage{multirow}
\usepackage{url}
\usepackage{array}
\usepackage{placeins}
\usepackage{float}
\usepackage{hyperref}

\title{CoMO4D: Temporally Consistent Multi-Object 4D Generation from a Single Monocular Video}

\author{Zhenyong Wei$^{1,2}$ \quad Wangzheng Cheng$^{1}$ \quad Hao Yang$^{1}$ \quad Ziyi Zhu$^{1}$ \\
Weizhong Zhang$^{2}$ \quad Zhongming Jin$^{1}$ \quad Xian-Sheng Hua$^{1}$ \\[4pt]
{\normalsize $^{1}$Tongji University \quad $^{2}$Fudan University}}

\iclrfinalcopy

\begin{document}
\maketitle

\lhead{}

\begin{abstract}
Observation-conditioned generative reconstruction of temporally consistent
multi-object 4D scenes from a monocular video is fundamental to dynamic
scene modeling, yet existing methods
often struggle to retain semantic object organization and maintain
spatial and temporal consistency under occlusion. We propose CoMO4D, a
structured generative 4D reconstruction framework that explicitly represents
each tracked dynamic rigid object with a single shared canonical geometry and a
sequence of frame-wise spatial states, thereby describing both the stable
object structure and its time-varying spatial evolution throughout the
video. CoMO4D combines monocular depth estimates with semantic cues to
construct object-level point-cloud sequences. At its core is a
spatiotemporal completion mechanism that integrates semantic-region and
inter-object relational reasoning, cross-frame temporal reasoning, and
adaptive gated fusion to aggregate complementary observations for
canonical geometry reconstruction and consistent frame-wise object-state
prediction. We further construct CoScene4D, a CARLA-based 4D dataset for
structured semantic, geometric, spatial, and temporal supervision.
CoMO4D is trained using CARLA-based CoScene4D together with nuScenes,
while V2X-Sep, Waymo, and PandaSet form three held-out test domains.
Quantitative pose and foreground-appearance results on all three test
datasets support cross-domain transfer of the reconstructed 4D object
representation.
\end{abstract}

\section{Introduction}

4D content creation broadly follows two paradigms: generation and
reconstruction. Generative methods synthesize dynamic 3D content from
sparse prompts by relying mainly on learned priors, while reconstruction
methods recover a specific scene from sufficiently informative
observations. Our setting lies between the two. Given only a monocular
video, observations are incomplete under occlusion and limited
viewpoints. We therefore formulate the task as observation-conditioned
generative 4D reconstruction: visible evidence anchors the result to the
observed scene, while learned priors complete unobserved geometry and
object states.

Multi-object 4D reconstruction requires persistent semantic identities,
object geometry, and frame-wise spatial states. Scene-centric methods
instead organize outputs around holistic geometry, points, trajectories,
or motion fields, leaving the canonical geometry and states of individual
objects less accessible.

Object-centric methods move closer to this goal, but occlusion and
viewpoint changes leave monocular object geometry partial and independently
estimated states ambiguous. Two complementary cues remain underused:
within-frame relations among co-visible objects and their supporting
environment, and identity-aligned observations of the same object across
frames.

\begin{figure}[H]
    \centering
    \IfFileExists{Figures/figure1.pdf}
    {\includegraphics[width=0.96\linewidth]{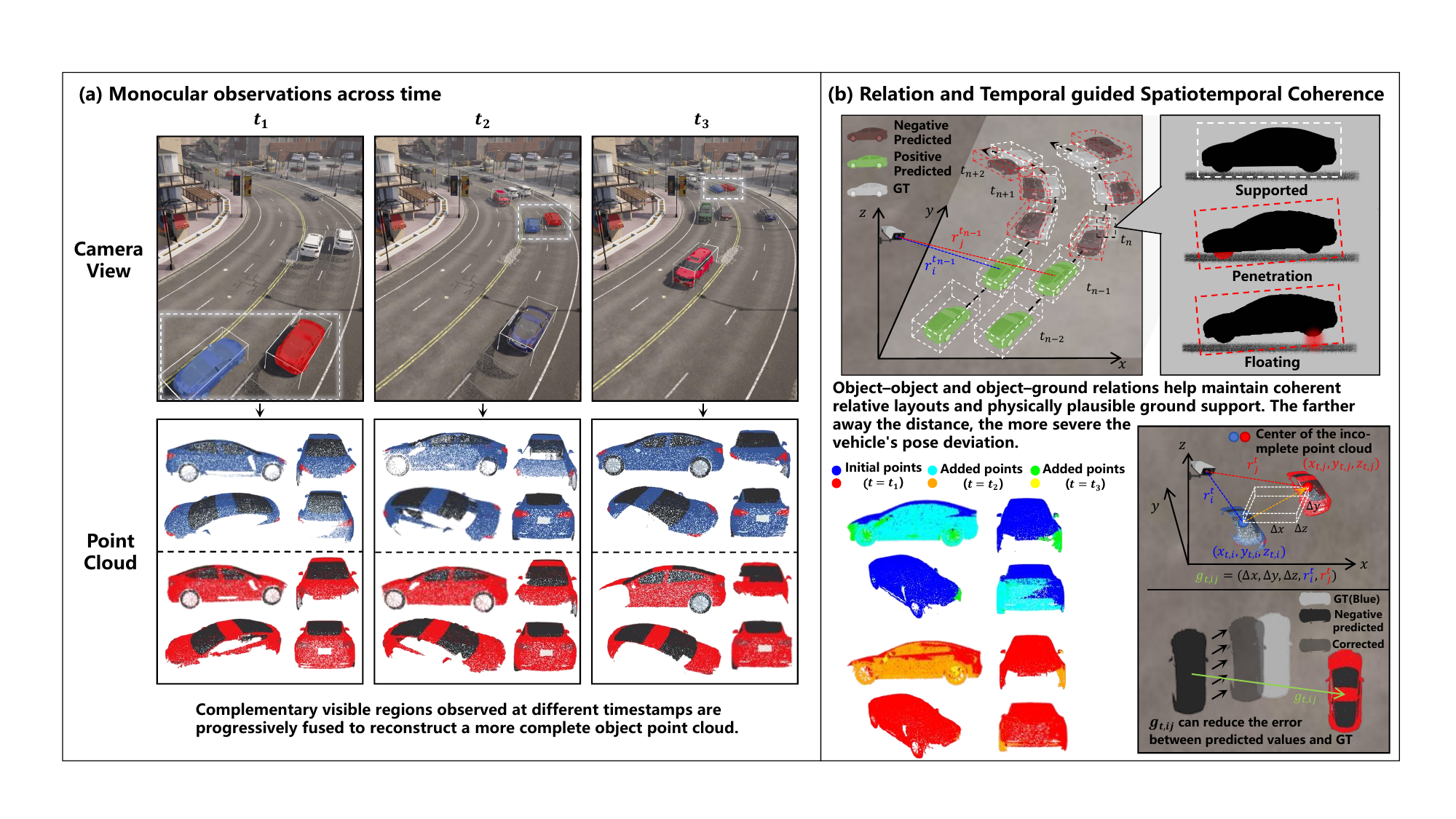}}
    {\fbox{\parbox[c][3.2cm][c]{0.94\linewidth}{\centering CoMO4D motivation figure placeholder.}}}
    \caption{Motivation for complementary temporal and relational reasoning
    in CoMO4D. (a) Different frames reveal complementary visible surfaces of
    moving vehicles, enabling more complete object geometry. (b)
    Object--object and object--scene relations constrain relative pose and
    contact, while temporal continuity reduces abrupt pose drift.}
    \label{fig:teaser}
\end{figure}

Figure~\ref{fig:teaser} makes these two sources of evidence concrete:
panel (a) shows how successive observations reveal complementary parts of
moving vehicles, while panel (b) shows how spatial relations and temporal
continuity constrain their evolving states.

Our key insight is that these two sources of evidence address different
parts of the ambiguity and should be modeled explicitly but in parallel.
Within each frame, semantically meaningful local regions and neighboring
objects provide spatial references for object-state estimation. Across frames,
the same persistent object provides complementary observations that help
recover missing geometry and stabilize its evolving state. Based on this
insight, we propose \textbf{CoMO4D}, which represents each persistent object
with one shared canonical geometry and a sequence of frame-wise translation,
orientation, and scale states. A Relation Module couples each dynamic object
with nearby semantic-region context and co-visible objects, while a Consistent
Object Temporal Module performs current-to-other-frame aggregation over
identity-aligned observations. Their outputs are combined with the original
object representation through adaptive gated fusion.

To support this setting, we further construct \textbf{CoScene4D}, a
CARLA-based 4D dataset with structured semantic, geometric, spatial, and
temporal supervision. CoMO4D is trained on CARLA-based CoScene4D together
with nuScenes, while V2X-Sep, Waymo, and PandaSet are reserved as three
external test domains. Pose and foreground-appearance results are available
on all three test datasets. Our main contributions are:

\begin{enumerate}
    \item We formulate monocular multi-object 4D modeling as
    observation-conditioned generative 4D reconstruction and propose
    CoMO4D, which reconstructs tracked dynamic rigid objects with shared
    canonical geometry and temporally aligned frame-wise spatial states
    from incomplete monocular observations.

    \item We introduce parallel relational and temporal reasoning. The
    Relation Module combines semantic local-region context with intra-frame
    object--object interactions, while the Temporal Module performs
    current-to-other-frame aggregation over identity-aligned observations.
    Adaptive gated fusion combines these complementary cues for geometry
    and object-state reconstruction.

    \item We construct CoScene4D with structured semantic, geometric,
    spatial, and temporal supervision, and evaluate cross-domain
    generalization by training on CARLA-based CoScene4D and nuScenes and
    evaluating on V2X-Sep, Waymo, and PandaSet.
\end{enumerate}

\section{Related Work}

We group prior 4D methods by scene-centric, object-centric, and
relational--temporal modeling.

\subsection{Scene-Centric 4D Reconstruction}

Scene-centric methods model dynamics with fields, Gaussians, trajectories,
or dense geometry. D-NeRF~\citep{pumarola2021dnerf} requires per-scene
optimization, while Dynamic 3D Gaussians~\citep{luiten2024dynamic3dgaussians}
and 4D Gaussian Splatting~\citep{wu20244dgaussiansplatting} are commonly
developed with calibrated multi-view observations.
GFlow~\citep{wang2025gflow} uses monocular depth and optical flow, and
Shape of Motion~\citep{wang2025shapeofmotion} reconstructs long-range
3D trajectories. Feed-forward Geo4D~\citep{jiang2025geo4d},
MoRe~\citep{fang2026more}, and Any4D~\citep{karhade2026any4d} estimate
geometry and motion using pretrained backbones. These representations
rarely expose semantic objects with shared canonical geometry and
frame-wise states.

\subsection{Object-Centric 4D Generation and Modeling}

LASR~\citep{yang2021lasr} uses per-video optimization for articulated
objects, while Motion 3-to-4~\citep{chen2026motion3to4} predicts mesh
trajectories; both mainly target a single object.
DreamScene4D~\citep{chu2024dreamscene4d} and
Robust4DGen~\citep{chu2025robust4dgen} construct per-object Gaussians
from tracks for multi-object generation, but primarily recompose
independently modeled entities. 4D
Primitive-M\^{a}ch\'{e}~\citep{mazur2026primitive} groups rigid
primitives by motion without
semantic object alignment. CoMO4D instead couples relations among
tracked dynamic rigid objects with their identity-aligned states.

\subsection{Relational and Temporal Modeling}

Lift4D~\citep{litman2026lift4d} combines single-view 3D estimation, diffusion priors, and test-time optimization for temporally consistent dynamic-object completion, but does not explicitly model relations among multiple persistent semantic objects.

SlotFormer~\citep{wu2023slotformer} and Object-Centric Video Prediction via Decoupling of Object Dynamics and Interactions~\citep{villarcorrales2023decoupling} model object dynamics and interactions in learned latent spaces.
Both target future video prediction rather than metric multi-object 4D generation with canonical geometry and frame-wise spatial states.
MIDI~\citep{huang2025midi} improves inter-object coherence in static 3D generation but does not model temporal evolution, while DSG-DETR~\citep{feng2023dsgdetr} predicts evolving discrete relations over 2D object tracklets rather than continuous 3D object states.
CoMO4D instead uses identity-aligned 3D object--time representations to
couple intra-frame relations with cross-frame state evolution.

\section{Method}
\label{sec:method}

\begin{figure}[t]
    \centering
    \IfFileExists{Figures/figure2.pdf}
    {\includegraphics[width=0.97\linewidth]{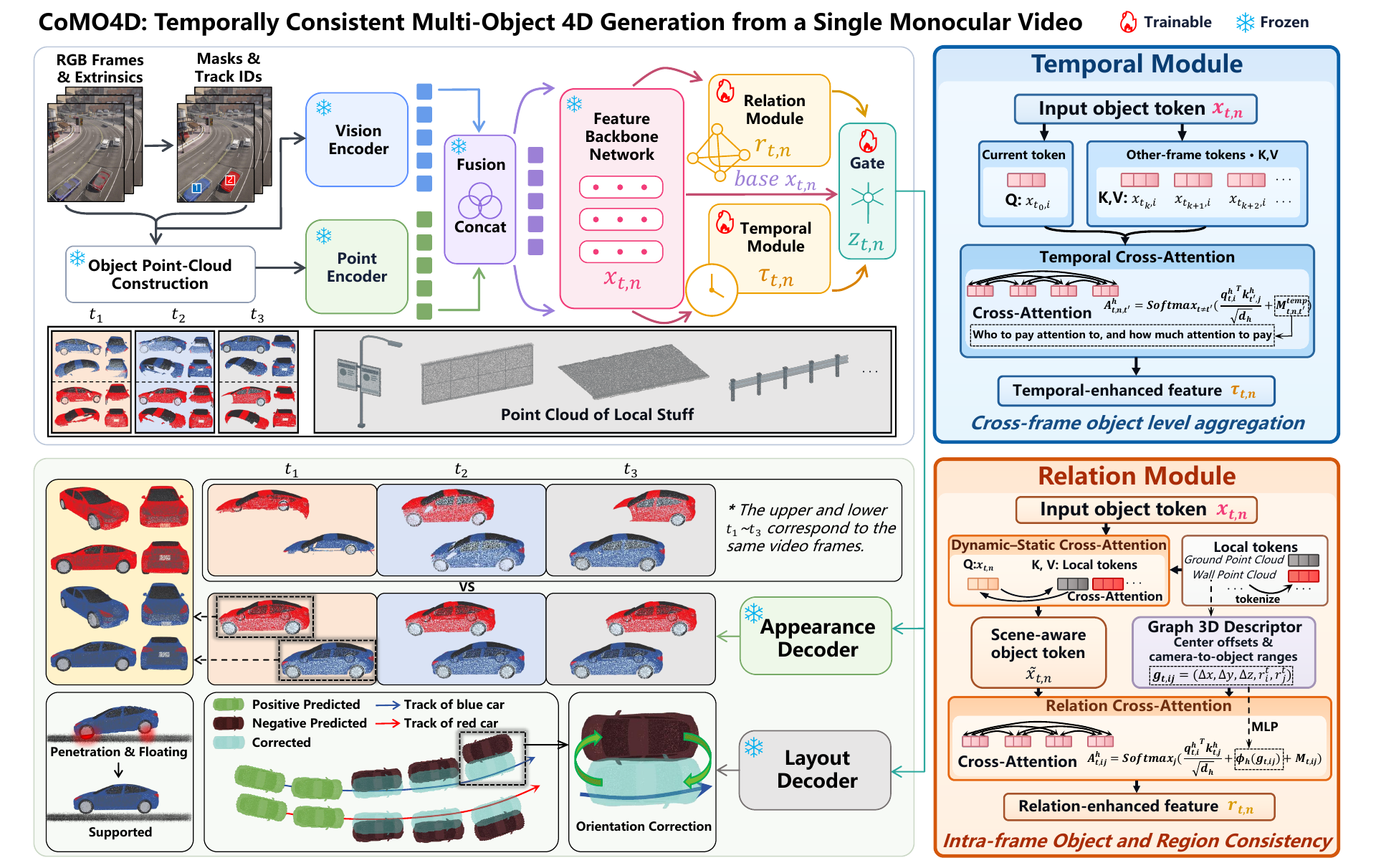}}
    {\fbox{\parbox[c][3.2cm][c]{0.94\linewidth}{\centering CoMO4D pipeline figure placeholder.}}}
    \caption{Overview of the CoMO4D pipeline. CoMO4D constructs object-level
    representations from a monocular video, performs semantic-region-conditioned
    relational modeling and current-to-other-frame temporal modeling with
    adaptive gated fusion, and generates canonical geometry together with
    frame-wise object translation, orientation, and scale.}
    \label{fig:pipeline}
\end{figure}

\subsection{Object-Level Point Cloud Construction}
\label{subsec:point_cloud_construction}

As shown in Figure~\ref{fig:pipeline}, CoMO4D takes a monocular RGB video
$\mathcal{I}=\{I_t\}_{t=1}^{T}$ as its raw input. A preprocessing stage
obtains frame-wise depth maps $\mathcal{D}=\{D_t\}$, instance masks
$\mathcal{M}=\{M_{t,n}\}$, temporally consistent Track IDs, and camera
intrinsics and poses from the video. These quantities are treated as
processed auxiliary information rather than additional sensing inputs.
The camera parameters provide geometric conditioning for viewpoint-aware
feature extraction and coordinate transformation.

For each frame, valid depth pixels are back-projected into the camera
coordinate system. We adopt a point-based object representation, following
common practice in point-cloud learning
~\citep{qi2017pointnet,qi2017pointnetplusplus,zhao2021pointtransformer,misra20213detr},
and use the instance mask to select the points belonging to object $n$:
\begin{equation}
    \label{eq:object_point_cloud}
    \mathcal{P}_{t,n}
    =
    \left\{
    D_t(u,v)K_t^{-1}[u,v,1]^{\top}
    \;\middle|\;
    M_{t,n}(u,v)=1
    \right\}.
\end{equation}
The resulting object-level point cloud $\mathcal{P}_{t,n}$ represents
the visible object surface in frame $t$. The partial observations are
organized across frames to provide geometric evidence for subsequent
relational, temporal, and geometry modeling.

\subsection{Object-Level Point Cloud Feature Extraction}
\label{subsec:object_feature_extraction}

RGB features provide appearance and semantic cues, while object
point-cloud features describe visible geometric structure. After
projection into a shared hidden space, the visual tokens
$\mathbf{V}_{t,n}$ and geometric tokens $\mathbf{G}_{t,n}$ are
concatenated to form the Object Token $\mathbf{O}_{t,n}$:
\begin{equation}
    \label{eq:object_token}
    \mathbf{O}_{t,n}
    =
    [\mathbf{V}_{t,n};\mathbf{G}_{t,n}].
\end{equation}
To obtain a fixed-dimensional representation for subsequent relation
and temporal modeling, we prepend a shared learnable aggregation token
$\mathbf{q}^{\mathrm{obj}}$~\citep{dosovitskiy2021image}. This compact
aggregation is also related to learnable query and latent representations
used in DETR and Perceiver
~\citep{carion2020end,jaegle2021perceiver}.
Frame-specific temporal and camera embeddings are added to identify the
timestamp and viewpoint. The conditioned token sequence is then processed
by a lightweight Transformer:
\begin{equation}
    \label{eq:object_feature_extraction}
    \mathbf{H}_{t,n}
    =
    \operatorname{Transformer}\!\left(
    [\mathbf{q}^{\mathrm{obj}}+\mathbf{e}_{t}^{\mathrm{time}}
    +\mathbf{e}_{t}^{\mathrm{cam}}
    \ ;\
    \mathbf{O}_{t,n}+\mathbf{e}_{t}^{\mathrm{time}}
    +\mathbf{e}_{t}^{\mathrm{cam}}]
    \right).
\end{equation}
Here, $\mathbf{H}_{t,n}\in\mathbb{R}^{(L+1)\times C}$ contains the
updated aggregation token and $L$ updated local tokens. We define the
first output token as the fixed-dimensional object representation,
$\mathbf{x}_{t,n}=\mathbf{H}_{t,n}[0]\in\mathbb{R}^{C}$, while
$\mathbf{H}_{t,n}[1{:}]$ retains fine-grained appearance and geometric
evidence for canonical geometry generation. Thus, $\mathbf{x}_{t,n}$
is a compact summary derived from the complete token sequence
$\mathbf{H}_{t,n}$ rather than an independent feature.

\subsection{Relational and Temporal Modeling}
\label{subsec:relational_temporal_modeling}

We collect all object representations into the object--time tensor
\begin{equation}
    \label{eq:object_time_tensor}
    \mathbf{X}
    =
    [\mathbf{x}_{t,n}]_{t=1,n=1}^{T,N}
    \in
    \mathbb{R}^{B\times T\times N\times C}.
\end{equation}
Although each object token contains its own appearance and geometric
information, independently formed representations do not explicitly
encode the surrounding semantic context, the spatial configuration of
co-visible objects, or complementary observations of the same persistent
object at other timestamps. CoMO4D therefore feeds the original object
representations into two parallel branches. The Relation Module first
relates each dynamic object to nearby semantic local regions and then to
other valid objects in the same frame. In parallel, the Temporal Module
uses the current object token to retrieve information from other timestamps
of the same Track. Their outputs are subsequently combined with the
original object representation through channel-wise adaptive gated fusion.

\noindent\textbf{Region-Conditioned Relation Module.}

For each frame, the Relation Module uses two spatial references:
semantic local regions, such as ground, walls, and guardrails that are
not compact object instances, provide contextual geometry; co-visible
objects provide relative layout cues. This extends relational and
scene-graph reasoning~\citep{hu2018relation,zellers2018neuralmotifs,wald20203dssg}
to partial 3D observations.

Using processed depth, semantic labels, instance masks, and camera
parameters, we select nearby region pixels
$\Omega^{\mathrm{reg}}_{t,n}$ for object $n$ and back-project them as in
Eq.~\ref{eq:object_point_cloud} to obtain $\mathcal{S}_{t,n}$.
Semantic labels group the regions, and
$\operatorname{MLP}_{\mathrm{reg}}$ maps their sampled 3D points to
tokens $\mathbf{s}_{t,n,k}$ used as cross-attention keys and values.

We then perform dynamic--static cross-attention. The current object
representation provides the query, while the local semantic-region tokens
provide keys and values:
\begin{equation}
    \label{eq:region_attention}
    \alpha_{t,n,k}
    =
    \operatorname{Softmax}_{k}
    \left(
    \frac{\mathbf{q}_{t,n}^{\top}\mathbf{k}^{s}_{t,n,k}}{\sqrt{d}}
    +M^{s}_{t,n,k}
    \right),
\end{equation}
\begin{equation}
    \label{eq:region_context}
    \mathbf{c}^{s}_{t,n}
    =
    \sum_{k}\alpha_{t,n,k}\mathbf{v}^{s}_{t,n,k}.
\end{equation}
The resulting semantic-region context is introduced through a residual
update,
\begin{equation}
    \label{eq:region_residual}
    \widetilde{\mathbf{x}}_{t,n}
    =
    \operatorname{LN}
    \left(
    \mathbf{x}_{t,n}
    +
    \boldsymbol{\gamma}_{t,n}\odot
    W_s\mathbf{c}^{s}_{t,n}
    \right).
\end{equation}
When the region is the supporting ground, its geometry supplies height
and contact cues that help reduce penetration and floating.

After incorporating local semantic-region context, we first construct the
point-cloud-based pairwise relation used for object--object reasoning.
Let $\mathbf{c}^{c}_{t,i}$ and $\mathbf{c}^{c}_{t,j}$ denote the centers
of the currently observed partial point clouds of objects $i$ and $j$ in
the camera coordinate system, respectively. We define
\begin{equation}
    \label{eq:pointcloud_relation}
    \mathbf{g}_{t,ij}
    =
    [\Delta x_{t,ij},\Delta y_{t,ij},\Delta z_{t,ij},
    r_{t,i},r_{t,j}]
    \in\mathbb{R}^{5},
\end{equation}
where
$[\Delta x_{t,ij},\Delta y_{t,ij},\Delta z_{t,ij}]^{\top}
=\mathbf{c}^{c}_{t,j}-\mathbf{c}^{c}_{t,i}$,
$r_{t,i}=\|\mathbf{c}^{c}_{t,i}\|_2$, and
$r_{t,j}=\|\mathbf{c}^{c}_{t,j}\|_2$.
Thus, $\mathbf{g}_{t,ij}$ encodes the pairwise center offset and both
camera distances using only the current partial point clouds.

Conditioned on this relation vector, the Relation Module then performs
object--object cross-attention. For a current object $i$, the
region-conditioned representation $\widetilde{\mathbf{x}}_{t,i}$ acts as
the query, while the region-conditioned representations of the other
valid co-visible objects act as keys and values:
\begin{equation}
    \label{eq:relation_attention}
    A_{t,ij}^{h}
    =
    \operatorname{Softmax}_{j}
    \left(
    \frac{
    {\mathbf{q}_{t,i}^{h}}^{\top}\mathbf{k}_{t,j}^{h}
    }{\sqrt{d_h}}
    +
    \Phi_h(\mathbf{g}_{t,ij})
    +
    M_{t,ij}
    \right).
\end{equation}
The validity mask is defined by
\begin{equation}
    \label{eq:relation_mask}
    M_{t,ij}
    =
    \begin{cases}
        0, & \text{if $i$ and $j$ are valid at $t$ and $i\neq j$},\\
        -\infty, & \text{otherwise}.
    \end{cases}
\end{equation}
The Relation Module therefore combines dynamic--static context from
semantic local regions with object--object spatial relations and produces
the relation-enhanced representation $\mathbf{r}_{t,n}$.

\noindent\textbf{Temporal Module.}

Unlike tracking-oriented cross-frame association
~\citep{meinhardt2022trackformer,zeng2022motr,doersch2023tapir,karaev2024cotracker},
the Temporal Module uses cross-frame evidence for geometry and
spatial-state recovery. It queries valid observations of the same Track
at other timestamps with the current original token
$\mathbf{x}_{t,n}$, rather than its region-conditioned update:
\begin{equation}
    \label{eq:temporal_attention}
    A_{t,n,t'}^{h}
    =
    \operatorname{Softmax}_{t'}
    \left(
    \frac{
    {\mathbf{q}_{t,n}^{h}}^{\top}\mathbf{k}_{t',n}^{h}
    }{\sqrt{d_h}}
    +
    M_{t,n,t'}^{\mathrm{temp}}
    \right).
\end{equation}
The temporal validity mask is defined as
\begin{equation}
    \label{eq:temporal_mask}
    M_{t,n,t'}^{\mathrm{temp}}
    =
    \begin{cases}
        0, & \text{if $n$ is valid at $t$ and $t'$, and $t'\neq t$},\\
        -\infty, & \text{otherwise}.
    \end{cases}
\end{equation}
The mask excludes missing and current-frame slots, allowing valid
same-Track observations to provide complementary evidence for the
temporally enhanced representation $\boldsymbol{\tau}_{t,n}$.

\noindent\textbf{Adaptive Gated Fusion.}

Inspired by adaptive branch selection~\citep{li2019selective} and gated
fusion~\citep{arevalo2017gated}, the gate predicts weights from the
concatenated base, relation, and temporal representations and normalizes
them across branches for each feature channel. The fused representation is
\begin{equation}
    \label{eq:gated_fusion}
    \mathbf{z}_{t,n}
    =
    \operatorname{LN}\!\left(
    \boldsymbol{\alpha}^{b}_{t,n}\odot\mathbf{x}_{t,n}
    +
    \boldsymbol{\alpha}^{r}_{t,n}\odot\mathbf{r}_{t,n}
    +
    \boldsymbol{\alpha}^{\tau}_{t,n}\odot\boldsymbol{\tau}_{t,n}
    \right).
\end{equation}
\subsection{Pose, Scale, and Canonical Geometry Generation}
\label{subsec:layout_geometry_generation}

The fused representation $\mathbf{z}_{t,n}$ is used for frame-wise
object-state prediction and Track-level canonical geometry generation.
The layout decoder predicts the object state directly from the fused
representation:
\begin{equation}
    \label{eq:layout_decoder}
    \left[
    \widehat{\mathbf{u}}_{t,n},
    \widehat{\boldsymbol{\rho}}_{t,n},
    \widehat{\boldsymbol{\ell}}_{t,n},
    \widehat{\kappa}_{t,n}
    \right]
    =
    f_{\mathrm{layout}}
    \left(
    \mathbf{z}_{t,n}
    \right).
\end{equation}
The frozen layout decoder predicts 13 values: 3D translation, continuous
6D rotation~\citep{zhou2019continuity}, 3D log-scale, and a scalar
translation-scale factor. In the camera coordinates used for training and
evaluation, translation is
$\widehat{\mathbf{p}}^{\,c}_{t,n}=\widehat{\kappa}_{t,n}
\widehat{\mathbf{u}}_{t,n}$. The Relation and Temporal Modules and adaptive
gate thus improve pose and scale by refining the conditioning feature
$\mathbf{z}_{t,n}$, without updating the decoder.

For each Track, learnable Track Queries cross-attend to updated local
observation tokens, fused object features, and viewpoint conditions across
valid frames. The frozen geometry decoder uses this evidence to generate
one shared canonical geometry; frame-wise translation, rotation, and scale
place it throughout the video.

\subsection{Learning Objective}
\label{subsec:learning_objectives}

Following the trainable/frozen configuration in
Figure~\ref{fig:pipeline}, the visual encoder, point encoder, feature
backbone, geometry decoder, and layout decoder are kept frozen. Only the
Relation Module, Temporal Module, and adaptive gating mechanism are
optimized. Gradients from the frame-wise object-state losses pass through
the frozen layout decoder to train these newly introduced representation
modules. The complete objective is
\begin{equation}
    \label{eq:layout_loss}
    \mathcal{L}
    =
    \mathcal{L}_{\mathrm{trans}}
    +
    \lambda_{\mathrm{rot}}
    \mathcal{L}_{\mathrm{rot}}
    +
    \lambda_{\mathrm{scale}}
    \mathcal{L}_{\mathrm{scale}}.
\end{equation}
Here, $\mathcal{L}_{\mathrm{trans}}$ measures the Euclidean translation
error in camera coordinates, $\mathcal{L}_{\mathrm{rot}}$ is the
rotation geodesic loss, and $\mathcal{L}_{\mathrm{scale}}$ supervises
the predicted three-dimensional log-scale. No separate relation,
temporal-consistency, or canonical-geometry loss is introduced.

\section{Experiments}
\label{sec:experiments}

We assess cross-domain quantitative performance, qualitative
viewpoint transfer, the contributions of the Relation and Temporal
Modules, and computational efficiency.

\subsection{Experimental Setup}
\label{sec:experimental_setup}

CoMO4D is trained on CARLA-based CoScene4D and nuScenes and tested on
V2X-Sep, Waymo, and PandaSet. Each monocular RGB video is accompanied by
standardized depth, instance masks, object associations, and camera
parameters. We report five pose metrics (Trans, Rot, Scale, RelTrans,
and Vel) and three foreground-appearance metrics (FG-PSNR, FG-SSIM,
and FG-LPIPS) on all three test datasets. Dataset inputs, evaluation protocols,
scale alignment, and training settings are detailed in
Appendix~\ref{sec:appendix_experimental_protocol}.

\subsection{Main Results}
\label{sec:main_comparison}

Tables~\ref{tab:pose_results} and~\ref{tab:appearance_results} report
pose and foreground-appearance results, respectively.
\begin{table}[t]
    \caption{Pose-related results on V2X-Sep, Waymo, and PandaSet. Best values within each dataset are shown in bold.}
    \label{tab:pose_results}
    \centering
    \small
    \setlength{\tabcolsep}{3pt}
    \renewcommand{\arraystretch}{1.05}
    \resizebox{\linewidth}{!}{%
    \begin{tabular}{@{}l|ccccc@{}}
        \toprule
        \textbf{Method}
        & \textbf{Trans. (m) $\downarrow$}
        & \textbf{Rot. ($^\circ$) $\downarrow$}
        & \textbf{Scale $\downarrow$}
        & \textbf{RelTrans (m) $\downarrow$}
        & \textbf{Vel. (m/s) $\downarrow$} \\
        \midrule
        \multicolumn{6}{@{}l}{\textbf{V2X-Sep}} \\
        SAM 3D Forloop~\citep{sam3dteam2025sam3d}
        & 5.7336 & 16.0912 & 0.8553 & 1.7793 & 2.3861 \\
        Any4D~\citep{karhade2026any4d}
        & 3.7986 & 11.5174 & 0.3885 & 2.8762 & 3.9414 \\
        MoRe~\citep{fang2026more}
        & 3.1446 & 13.6787 & 0.4404 & 2.5183 & 2.5107 \\
        CUPID
        & 2.2004 & 13.7369 & 0.3134 & 2.1394 & 4.0184 \\
        \cmidrule(lr){1-6}
        \textbf{CoMO4D (Ours)}
        & \textbf{1.8527} & \textbf{8.9879} & \textbf{0.1062}
        & \textbf{1.7130} & \textbf{2.0909} \\
        \midrule
        \multicolumn{6}{@{}l}{\textbf{Waymo}} \\
        SAM 3D Forloop~\citep{sam3dteam2025sam3d}
        & 3.2325 & 49.2011 & 0.4412 & 4.6529 & 2.4800 \\
        Any4D~\citep{karhade2026any4d}
        & 4.3986 & 22.4780 & 0.8460 & 7.0610 & 3.5136 \\
        MoRe~\citep{fang2026more}
        & 4.6866 & 23.4918 & 0.6340 & 7.2910 & 3.4627 \\
        CUPID
        & 4.6497 & 21.8920 & 0.9747 & 7.5846 & 3.9081 \\
        \cmidrule(lr){1-6}
        \textbf{CoMO4D (Ours)}
        & \textbf{2.7504} & \textbf{6.3724} & \textbf{0.1268}
        & \textbf{4.40} & \textbf{2.35} \\
        \midrule
        \multicolumn{6}{@{}l}{\textbf{PandaSet}} \\
        SAM 3D Forloop~\citep{sam3dteam2025sam3d}
        & 5.0302 & 11.2470 & 0.4058 & 4.3754 & 3.9705 \\
        Any4D~\citep{karhade2026any4d}
        & 6.9745 & 27.3912 & 0.5083 & 3.9878 & \textbf{3.4431} \\
        MoRe~\citep{fang2026more}
        & 5.4311 & 22.7567 & 0.8265 & 6.1366 & 5.1592 \\
        CUPID
        & 4.9294 & 10.5988 & 0.6192 & 4.5924 & 3.5459 \\
        \cmidrule(lr){1-6}
        \textbf{CoMO4D (Ours)}
        & \textbf{2.5095} & \textbf{10.0689} & \textbf{0.1958}
        & \textbf{3.8413} & 4.4343 \\
        \bottomrule
    \end{tabular}%
    }
\end{table}
\begin{table}[t]
    \caption{Foreground-appearance results on V2X-Sep, Waymo, and PandaSet. Best values within each dataset are shown in bold.}
    \label{tab:appearance_results}
    \centering
    \small
    \setlength{\tabcolsep}{5pt}
    \renewcommand{\arraystretch}{1.05}
    \begin{tabular}{@{}ll|ccc@{}}
        \toprule
        \textbf{Dataset} & \textbf{Method}
        & \textbf{FG-PSNR $\uparrow$}
        & \textbf{FG-SSIM $\uparrow$}
        & \textbf{FG-LPIPS $\downarrow$} \\
        \midrule
        \multirow{4}{*}{\textbf{V2X-Sep}}
        & SAM 3D Forloop~\citep{sam3dteam2025sam3d} & 13.35 & 0.161 & 0.477 \\
        & CUPID & 13.58 & \textbf{0.170} & 0.459 \\
        & Lift4D~\citep{litman2026lift4d} & 13.25 & 0.158 & 0.508 \\
        \cmidrule(lr){2-5}
        & \textbf{CoMO4D (Ours)} & \textbf{13.92} & 0.160 & \textbf{0.323} \\
        \midrule
        \multirow{4}{*}{\textbf{Waymo}}
        & SAM 3D Forloop~\citep{sam3dteam2025sam3d} & 25.4344 & 0.5528 & 0.1482 \\
        & CUPID & 25.1723 & 0.5520 & 0.1351 \\
        & Lift4D~\citep{litman2026lift4d} & 25.4186 & 0.5501 & 0.1482 \\
        \cmidrule(lr){2-5}
        & \textbf{CoMO4D (Ours)} & \textbf{26.0837} & \textbf{0.5626} & \textbf{0.1293} \\
        \midrule
        \multirow{4}{*}{\textbf{PandaSet}}
        & SAM 3D Forloop~\citep{sam3dteam2025sam3d} & 19.1526 & 0.6475 & 0.5215 \\
        & CUPID & 19.1610 & 0.6487 & 0.4978 \\
        & Lift4D~\citep{litman2026lift4d} & 19.1603 & 0.6488 & 0.5262 \\
        \cmidrule(lr){2-5}
        & \textbf{CoMO4D (Ours)} & \textbf{19.2643} & \textbf{0.6517} & \textbf{0.4778} \\
        \bottomrule
    \end{tabular}
\end{table}
Across all three datasets, CoMO4D achieves the lowest Trans, Rot, Scale,
and RelTrans errors. Its Vel error is lowest on V2X-Sep and Waymo, while
Any4D leads on PandaSet. For appearance, CoMO4D achieves the best FG-PSNR
and FG-LPIPS on V2X-Sep and all three metrics on Waymo and PandaSet;
CUPID has the highest V2X-Sep FG-SSIM. Together, the pose and appearance
results support cross-domain transfer of structured object states and
visual quality.

\begin{figure}[h]
    \centering
    \IfFileExists{Figures/figure3.pdf}
    {\includegraphics[width=0.96\linewidth]{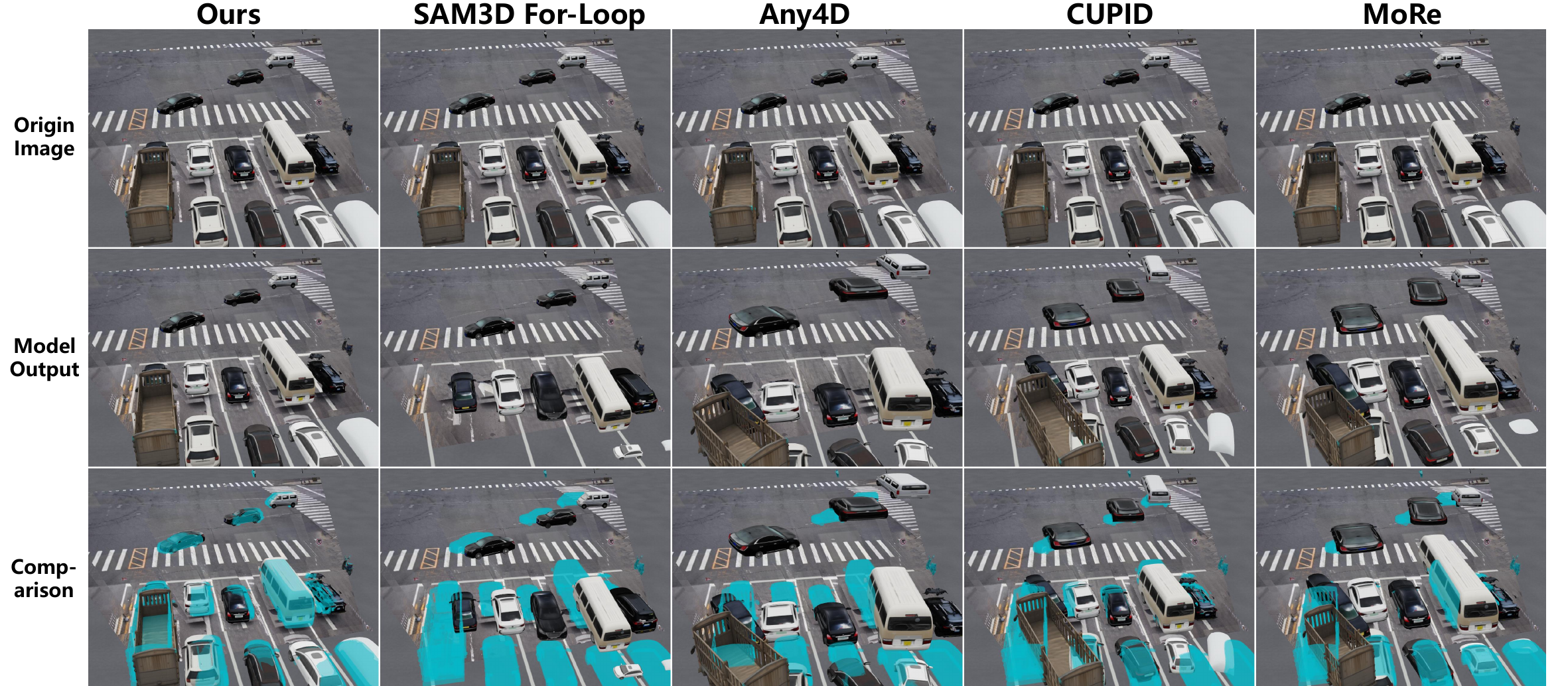}}
    {\fbox{\parbox[c][3.8cm][c]{0.94\linewidth}{\centering
    Same-scene qualitative comparison placeholder.}}}
    \caption{Qualitative comparison on the same V2X-Sep scene. CoMO4D is
    compared with representative baseline methods under the same observation
    setting, enabling direct comparison of object geometry, object states,
    and multi-object spatial configuration.}
    \label{fig:same_scene_comparison}
\end{figure}

Beyond the available quantitative results in
Tables~\ref{tab:pose_results} and~\ref{tab:appearance_results},
Figure~\ref{fig:same_scene_comparison} provides a direct visual comparison
between CoMO4D and representative baselines under the same V2X-Sep scene
and observation setting. The comparison focuses on the generated
multi-object 4D result, including object geometry, object state, and the
relative spatial configuration among objects. This visualization
complements the numerical evaluation by showing how the differences
between methods appear in the final structured scene output.

\subsection{Qualitative Results and Ablation Studies}
\label{sec:qualitative_results_ablation}

\begin{figure}[t]
    \centering
    \IfFileExists{Figures/figure4.pdf}
    {\includegraphics[width=0.96\linewidth]{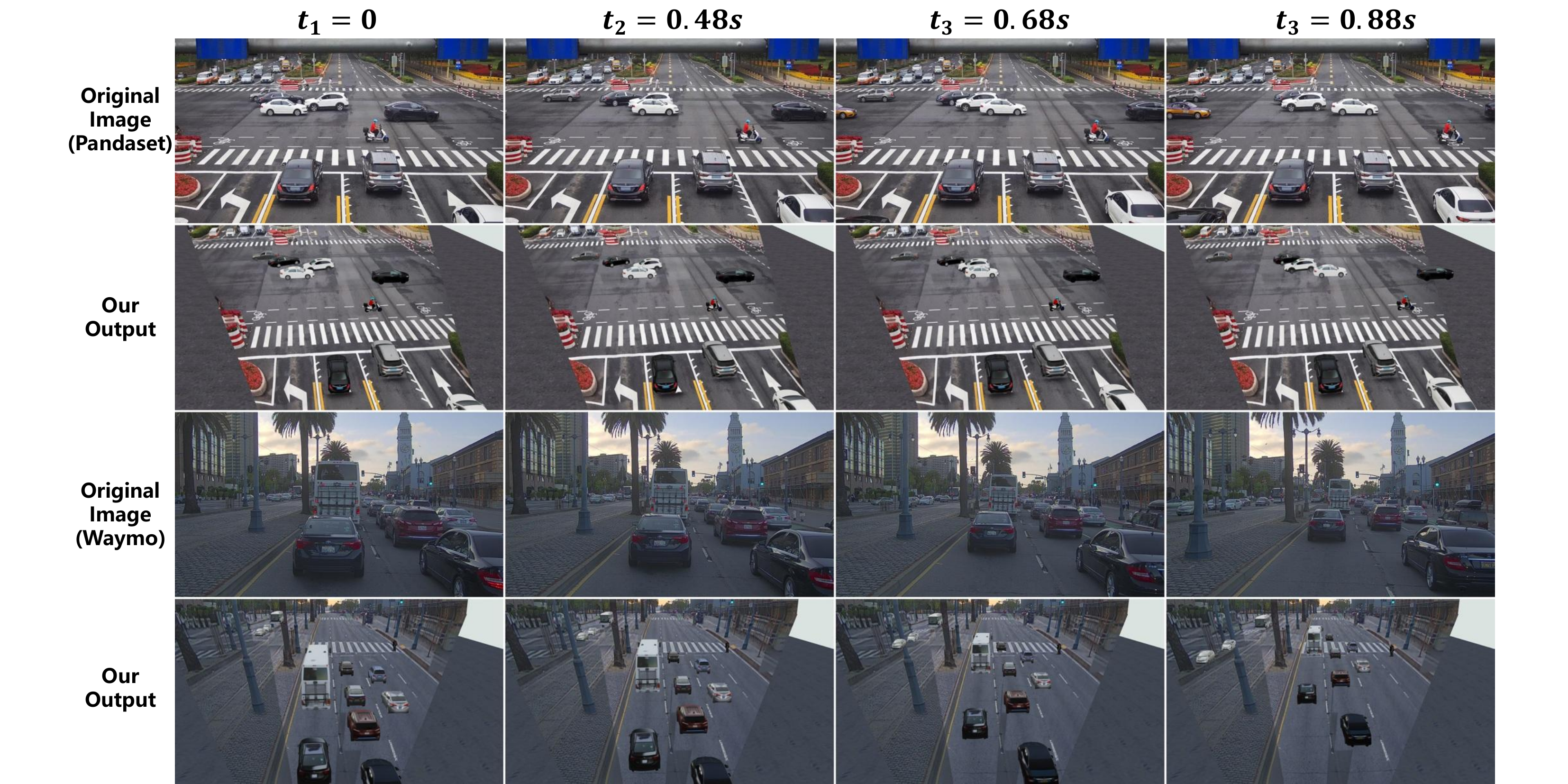}}
    {\fbox{\parbox[c][3.8cm][c]{0.94\linewidth}{\centering
    Multi-scene CoMO4D result placeholder.}}}
    \caption{Qualitative results on PandaSet (top) and Waymo (bottom).
    The examples show object reconstruction across consecutive frames
    in two real-world test datasets.}
    \label{fig:multi_scene_results}
\end{figure}

\noindent\textbf{Multi-Scene Qualitative Results.}
Figure~\ref{fig:multi_scene_results} shows how CoMO4D maintains coherent
persistent objects across scenes with varied layouts, motions, and
visibility conditions.

\begin{figure}[t]
    \centering
    \IfFileExists{Figures/figure5.pdf}
    {\includegraphics[width=0.96\linewidth]{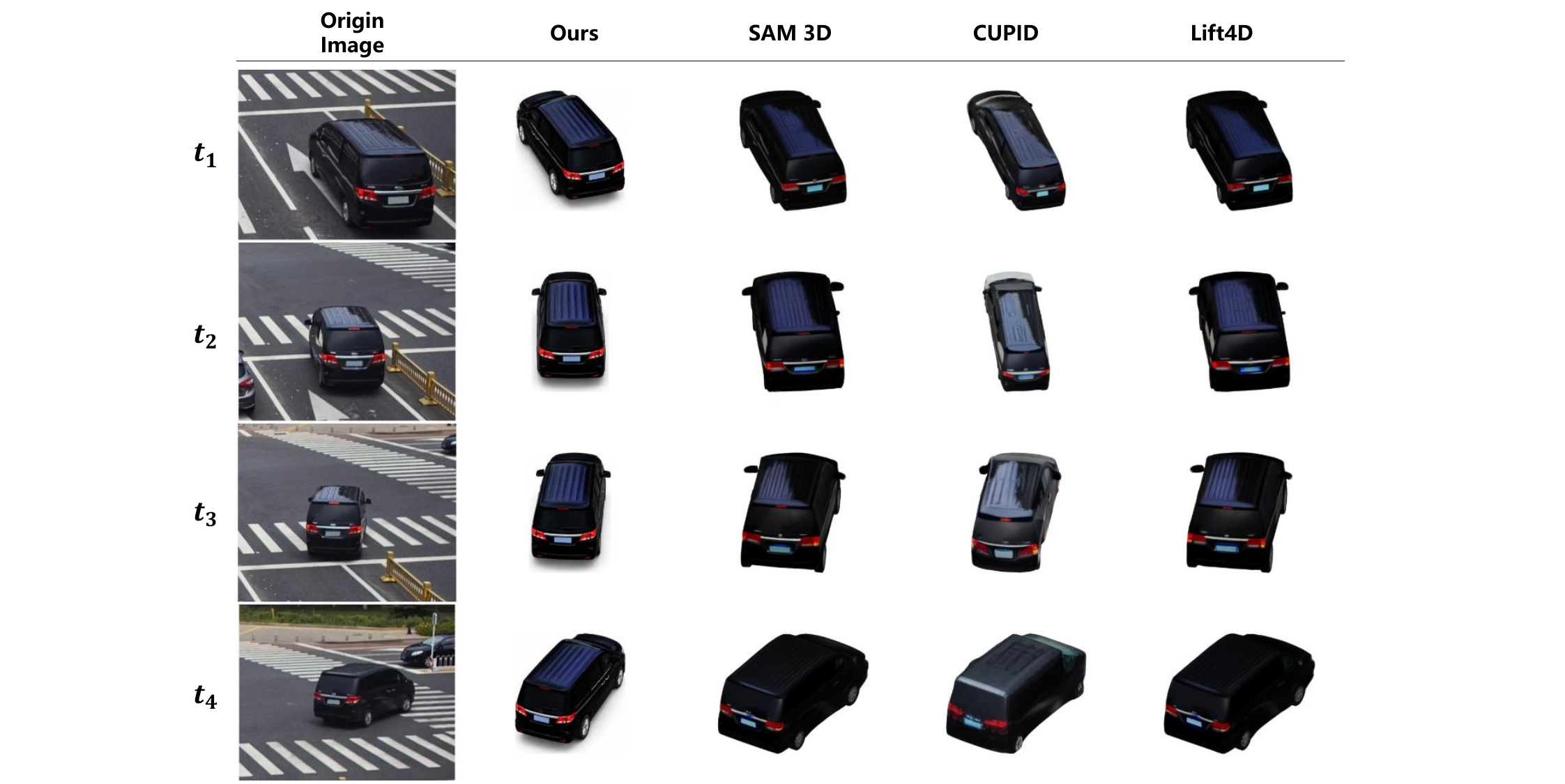}}
    {\fbox{\parbox[c][3.8cm][c]{0.94\linewidth}{\centering
    Object-level appearance comparison placeholder.}}}
    \caption{Object-level appearance comparison on V2X-Sep. The same object
    is compared across CoMO4D and representative baseline methods to
    visualize differences in object completeness, local geometric detail,
    and appearance coherence.}
    \label{fig:appearance_comparison}
\end{figure}

\noindent\textbf{Object-Level Appearance Comparison.}
Figure~\ref{fig:appearance_comparison} isolates the same object across
methods to compare completeness, local shape detail, and appearance
coherence.

\noindent\textbf{Ablation Studies.}
We ablate the Relation and Temporal Modules individually and jointly
under identical training settings (Table~\ref{tab:module_ablation}).

\begin{table}[H]
    \caption{Ablation of the Relation and Temporal Modules. Lower is better for all metrics.}
    \label{tab:module_ablation}
    \centering
    \small
    \setlength{\tabcolsep}{3.4pt}
    \renewcommand{\arraystretch}{1.05}
    \begin{tabular}{@{}l|ccccc@{}}
        \toprule
        \textbf{Variant}
        & \textbf{Trans $\downarrow$}
        & \textbf{Rot $\downarrow$}
        & \textbf{Scale $\downarrow$}
        & \textbf{RelTrans $\downarrow$}
        & \textbf{Vel $\downarrow$} \\
        \midrule
        w/o Relation & 1.62 & 11.20 & 0.155 & 1.95 & 0.29 \\
        w/o Temporal & 1.68 & 11.80 & 0.158 & 1.90 & 0.33 \\
        w/o Both & 1.82 & 12.80 & 0.170 & 2.05 & 0.36 \\
        \midrule
        \textbf{CoMO4D (Ours)} & \textbf{1.51} & \textbf{10.25} & \textbf{0.120} & \textbf{1.82} & \textbf{0.27} \\
        \bottomrule
    \end{tabular}
\end{table}
CoMO4D leads on all five metrics, while removing both branches yields
the largest errors. Removing Temporal degrades Trans, Rot, Scale, and Vel
more than removing Relation; removing Relation increases RelTrans more
(1.95 versus 1.90). These differences match the branches' cross-frame
and intra-frame roles, respectively.

CoMO4D also reduces average mesh-generation time by approximately
$6.7\times$ relative to SAM 3D Forloop on the same 30-clip protocol
without increasing peak GPU memory
(Appendix~\ref{sec:efficiency_comparison}).

\section{Conclusion}
CoMO4D performs observation-conditioned generative 4D reconstruction
from monocular video, combining identity-aligned temporal observations
with object and semantic-region relations to recover canonical geometry
and frame-wise states under occlusion. We also introduce CoScene4D, a
CARLA-based dataset and benchmark to be released with our implementation.
Pose and foreground-appearance results on V2X-Sep, Waymo, and PandaSet
support cross-domain transfer.

\section*{AI use statement}
Generative AI tools were used to assist with manuscript language editing,
LaTeX formatting, and figure and table preparation. The authors remain
responsible for verifying the experimental results, references, and final
manuscript content.

\bibliographystyle{iclr2027_conference}
\bibliography{iclr2027}

\clearpage
\appendix
\section{Experimental Protocol and Implementation Details}
\label{sec:appendix_experimental_protocol}

\subsection{Datasets and Inputs}
We use CARLA-based CoScene4D together with nuScenes for model training.
CoScene4D is described in Appendix~\ref{sec:coscene4d}; its structured
object-level annotations provide semantic, geometric, spatial, and temporal
supervision. Neither CARLA nor nuScenes is used as a quantitative test
domain. Instead, V2X-Sep, Waymo, and PandaSet form three external test
datasets for transfer evaluation. Each pose sample is an eight-frame
monocular clip. V2X-Sep contains 750 test clips from 21 sequences at
five roadside intersections, sampled at 10 fps. PandaSet contains 774
test clips from 41 driving scenes, also at 10 fps. The Waymo
vehicle evaluation uses clips from its three forward-facing cameras and
retains annotated vehicles at 1--50 m. CoMO4D uses depth estimated
from RGB by a monocular model, together with prepared object
associations, instance masks, and camera parameters. LiDAR scans,
projected LiDAR depth, and 3D
boxes are not passed to CoMO4D. Dataset-specific sensor annotations are
reserved for reference construction and evaluation: V2X-Sep projects
roadside LiDAR for reference depth and ground planes, PandaSet uses
derived masks for object matching, and Waymo projects LiDAR boxes to
create evaluation mask proxies. Baselines receive the prepared inputs
required by their respective protocols.

\subsection{Evaluation Settings}
The three test datasets use the same five pose-metric columns:
Translation Error (Trans, m), Rotation Error (Rot, degrees), Scale
Error (Scale, unitless), Relative Translation Error (RelTrans, m),
and Velocity Error (Vel, m/s).
The appearance table uses FG-PSNR, FG-SSIM, and FG-LPIPS. Pose and
appearance measurements are available for all three test datasets. Lower values
are better for Trans, Rot, Scale, RelTrans, Vel, and FG-LPIPS, whereas higher values are better
for FG-PSNR and FG-SSIM. The five pose metrics and their evaluation
targets are summarized in Table~\ref{tab:evaluation_metrics}.
Pose comparisons use object--frame slots with valid ground truth and
valid predictions from all five pose methods, so each method is evaluated
on the same slots. On V2X-Sep, the five-way intersection contains
17,621 valid vehicle--frame observations across 750 clips: 15,701 cars,
814 vans, 569 trucks, and 537 buses. It contains 2,223 clip-level
object tracks eligible for Vel. On PandaSet, the comparison uses
forward-facing objects within 35~m and excludes pedestrians, leaving
2,038 common valid object--frame observations across 774 clips
(2,793 before removing 755 pedestrian observations). These yield
264 eligible tracks for Vel and 2,961 within-frame object pairs for
RelTrans. Waymo evaluates vehicles within 1--50~m and has 378 common
valid vehicle--frame observations. These object--frame and clip-level
track counts are distinct from the number of unique physical objects.

\subsection{Baseline Protocols and Scale Alignment}
We compare CoMO4D with SAM 3D Forloop~\citep{sam3dteam2025sam3d},
Any4D~\citep{karhade2026any4d}, MoRe~\citep{fang2026more},
CUPID, and Lift4D~\citep{litman2026lift4d}. The pose and appearance
tables report methods with results for their respective metric families.
The pose-evaluation pipeline converts method-native outputs to a common
camera convention, performs dataset-specific scale alignment and
validation-only yaw calibration, and then computes metrics on common
valid object--frame slots. Scale factors apply jointly to translation
and object dimensions, never to rotation. CoMO4D retains its native
metric scale; the other methods follow their respective ground-anchored,
internally scaled, or native-scale protocols described below.

The SAM 3D Forloop entry follows a frame-wise for-loop protocol: for every valid
frame--object slot, the official SAM 3D Objects stage-1 model independently
processes the RGB frame and the shared instance mask, using its own
RGB-derived point map. Its predicted camera-frame pose is converted to our
common camera convention, and its canonical point-cloud extent is scaled
to obtain the three-dimensional object size. No state is passed between
frames; Track IDs index the shared object slots but are not fed to the
SAM 3D Objects model. A category-wise yaw offset is calibrated on held-out
validation data for evaluation.

\paragraph{Common coordinate and rotation convention.}
Before evaluation, native predictions and reference states are expressed
in a common camera frame with $x$ forward, $y$ left, and $z$ up. Outputs
stored with $y$ pointing right are converted by
\begin{equation}
    \label{eq:pose_axis_alignment}
    S=\operatorname{diag}(1,-1,1),\qquad
    \mathbf{t}^{\mathrm{ccf}}=S\mathbf{t}^{\mathrm{src}},\qquad
    R^{\mathrm{ccf}}=S R^{\mathrm{src}} S.
\end{equation}
The six-dimensional rotation representation is reconstructed from the
first two columns of the converted rotation matrix, rather than flipping
its coordinates independently. Method outputs already stored in this
common frame are not converted again. For vehicle heading, a $180^\circ$
reversal is treated as equivalent. Only SAM 3D Forloop and CUPID receive
a category-wise constant yaw offset estimated on held-out validation
data; the vehicle offset uses a doubled-angle circular mean. CoMO4D uses
the identity offset, while Any4D and MoRe receive no yaw calibration.
If no held-out validation set is available, the offset is zero; no
offset is fitted on test annotations.

\paragraph{V2X-Sep ground anchoring.}
The V2X-Sep cache supplies a ground plane
$\mathbf{n}^{\top}\mathbf{p}+d=0$ derived from roadside LiDAR. For each
of the four predicted box-bottom corners $\mathbf{B}_k$ (the face whose
local normal is most opposite gravity), ground contact gives the
candidate $\alpha_k=-d/(\mathbf{n}^{\top}\mathbf{B}_k)$. A single scale
factor for each method and clip is the weighted median of valid positive
candidates, with weight $|\mathbf{n}^{\top}\mathbf{B}_k|$, without
residual-based rejection; the same factor
applies to all its object translations and dimensions, but not rotations.
CoMO4D retains its native metric scale. SAM 3D Forloop and CUPID use the
ground-anchored factor, while MoRe's corresponding factor is already
applied by its adapter and is not applied twice. Any4D uses a fixed
ground-scale factor of $2.1672$ obtained from ground-plane probes. No
factor is fitted to ground-truth 3D boxes.

\paragraph{PandaSet mask anchoring.}
PandaSet constructs a ground plane for each frame from the calibrated
camera pose, assuming road height near zero in world coordinates. Its
pose comparison is limited to forward depth at most 35~m after excluding
pedestrians; at greater distances, depth-derived object geometry is
less reliable under this protocol. To
avoid selecting a predicted box bottom from an uncertain orientation,
the contact anchor is taken from the instance mask: its bottom row is
the $97.5$th percentile of mask-pixel row coordinates, and the nearby
column is their median. The corresponding camera ray intersects the
ground plane at $\mathbf{P}$. With predicted raw translation
$\mathbf{t}_{\mathrm{raw}}$, ground normal $\mathbf{n}$, and
$h$ equal to the smallest predicted object dimension, the candidate
scale is
\begin{equation}
    \label{eq:mask_ground_scale}
    \alpha_{\mathrm{mask}}=
    \frac{\mathbf{P}^{\top}\widehat{\mathbf{u}}}
    {\|\mathbf{t}_{\mathrm{raw}}\|_2-
     \frac{h}{2}\mathbf{n}^{\top}\widehat{\mathbf{u}}},
    \qquad
    \widehat{\mathbf{u}}=
    \frac{\mathbf{t}_{\mathrm{raw}}}
    {\|\mathbf{t}_{\mathrm{raw}}\|_2}.
\end{equation}
The clip-level factor is the unweighted median over valid object--frame
candidates. CoMO4D is kept at native metric scale; SAM 3D Forloop, MoRe,
and CUPID use the applicable mask-ground factor. Any4D is left unscaled
when its dataset-level factor lies within $0.2$ of one. PandaSet reference
orientation is reconstructed with the annotated length axis as heading,
width as the second axis, and up as the third, rather than using the
cached axis-permuted rotation field.

\paragraph{Waymo mask anchoring.}
Waymo uses the same mask-bottom construction and
Eq.~\ref{eq:mask_ground_scale}, with the ground plane supplied by its
calibrated vehicle cache. Ground-truth translation is the geometric
center of the LiDAR box, so neither the reference nor native prediction
is shifted upward from a ground pivot. Native CoMO4D and SAM 3D Forloop
pose files receive the axis conversion in
Eq.~\ref{eq:pose_axis_alignment}; frozen Any4D, MoRe, and CUPID common-frame
outputs are not flipped again. Any scale previously embedded in an
adapter output is first removed, then the common mask-ground factor is
recomputed for each method and clip. This factor is applied to SAM 3D
Forloop, MoRe, and CUPID. CoMO4D remains at native metric scale; Any4D
uses a dataset-level factor only when its median mask-ground estimate
differs from one by more than $0.2$. In every case, a selected scale
multiplies both translation and object dimensions, never rotation.

\subsection{Training Settings}
\label{sec:implementation_details}
We train CoMO4D using the AdamW optimizer with an initial learning rate
of $1\times10^{-4}$. The batch size is set to 8, and the model is trained
for 5 epochs using cosine annealing with a 5\% linear warm-up. Each
training sample contains an eight-frame monocular clip. The default
loss weights are $\lambda_{\mathrm{rot}}=0.2$ and
$\lambda_{\mathrm{scale}}=0.1$. Model checkpoints and hyperparameters are
selected on the validation split according to Translation Error. All
experiments are conducted on 8 NVIDIA A100 GPUs, and the reported
values are averaged over 3 independent runs.

\subsection{Efficiency}
\label{sec:efficiency_comparison}

We evaluate whether the additional relational--temporal reasoning
introduces a prohibitive computational cost. We compare CoMO4D with SAM 3D Forloop
under the same hardware and inference pipeline over 30 clips, reporting
average mesh-generation time, peak GPU memory utilization, and
GPU-memory-seconds in
Table~\ref{tab:efficiency_comparison}.

\begin{table}[H]
    \caption{Efficiency comparison with SAM 3D Forloop averaged over 30 clips. Lower is better for generation time and GPU-memory-seconds.}
    \label{tab:efficiency_comparison}
    \centering
    \small
    \setlength{\tabcolsep}{5pt}
    \renewcommand{\arraystretch}{1.25}

    \begin{tabular}{@{}l|ccc@{}}
        \toprule
        \textbf{Method}
        & \shortstack{\textbf{Mesh generation}\\\textbf{time $\downarrow$}}
        & \shortstack{\textbf{Peak GPU}\\\textbf{memory}}
        & \shortstack{\textbf{GPU-memory-}\\\textbf{seconds $\downarrow$}} \\
        \midrule
        SAM 3D Forloop
        & 10m 52s
        & 26.7\% (21.4 / 80 GiB)
        & 13,944 GiB$\cdot$s \\
        \midrule
        \textbf{CoMO4D (Ours)}
        & \textbf{1m 38s}
        & 26.7\% (21.4 / 80 GiB)
        & \textbf{2,091 GiB$\cdot$s} \\
        \bottomrule
    \end{tabular}
\end{table}

The efficiency result is favorable rather than merely comparable. CoMO4D
reduces average mesh-generation time from 10 minutes 52 seconds to 1 minute
38 seconds, approximately a $6.7\times$ reduction, while peak GPU memory
remains unchanged at 26.7\% (21.4 GiB on an 80-GiB GPU). Consequently,
GPU-memory-seconds decrease from 13,944 to 2,091 GiB$\cdot$s, again by about
$6.7\times$. Thus, the gains reported above do not require higher peak GPU
memory and are accompanied by substantially lower end-to-end generation
cost.

\section{CoScene4D Dataset}
\label{sec:coscene4d}

We construct \textbf{CoScene4D}, a CARLA-based 4D dataset that provides
structured semantic, geometric, spatial, and temporal supervision for
dynamic-scene research. Although the experiments in this paper focus on
temporally consistent multi-object 4D generation, the full dataset is
designed as a broader resource and additionally retains static
infrastructure, dense metric geometry, surface information, persistent
identities, and structured spatial and functional relations.

Under the primary CoMO4D protocol, one monocular RGB stream is treated
as the raw visual input. Estimated depth, instance masks, persistent
Track IDs, and camera intrinsics and poses are standardized preprocessing
outputs. Ground-truth depth, simulator-native geometry, and additional
synchronized observations are retained for supervision, reference
construction, and the broader tasks supported by CoScene4D rather than
being exposed as multi-view inputs to CoMO4D.

Table~\ref{tab:dataset_comparison} compares CoScene4D with CARLA-4D~\citep{carla4d}, RealGraph~\citep{lin2023realgraph}, HOI4D~\citep{hoi4d}, SEED4D~\citep{seed4d}, and StaDy4D~\citep{stady4d} in terms of the object-centric 4D supervision explicitly provided by their official releases. A check mark denotes directly available information; indirectly derivable information is not counted. Instance-level annotation includes instance masks, boxes, or instance-associated labels. Object-level geometry requires an instance-specific mesh or dense surface reference beyond a 3D bounding box, while inter-object relations denote explicit relational annotations or independently defined evaluation targets.

\begin{table}[htbp]
    \caption{Comparison of object-centric 4D supervision}
    \label{tab:dataset_comparison}
    \centering
    \footnotesize
    \setlength{\tabcolsep}{2pt}
    \renewcommand{\arraystretch}{1.35}
    \begin{tabular*}{0.96\linewidth}{@{\extracolsep{\fill}}lcccccc@{}}
        \toprule
        \textbf{Property}
        & \textbf{CARLA-4D}
        & \textbf{RealGraph}
        & \textbf{HOI4D}
        & \textbf{SEED4D}
        & \textbf{StaDy4D}
        & \textbf{CoScene4D} \\
        \midrule
        \textbf{Source}
        & \shortstack{Synthetic\\driving}
        & \shortstack{Real\\multi-view}
        & \shortstack{Real RGB-D\\interaction}
        & \shortstack{Synthetic\\driving}
        & \shortstack{Synthetic\\driving}
        & \shortstack{Synthetic\\driving} \\
        \midrule
        \textbf{Dense metric depth}
        & $\checkmark$ & $\times$ & $\checkmark$ & $\checkmark$ & $\checkmark$ & $\checkmark$ \\
        \textbf{Instance annotations}
        & $\times$ & $\checkmark$ & $\checkmark$ & $\checkmark$ & $\checkmark$ & $\checkmark$ \\
        \textbf{Persistent object IDs}
        & $\times$ & $\checkmark$ & $\checkmark$ & $\times$ & $\checkmark$ & $\checkmark$ \\
        \textbf{Object-level geometry}
        & $\times$ & $\times$ & $\checkmark$ & $\times$ & $\times$ & $\checkmark$ \\
        \textbf{Inter-object relations}
        & $\times$ & $\checkmark$ & $\times$ & $\times$ & $\times$ & $\checkmark$ \\
        \textbf{Per-object motion}
        & $\times$ & $\checkmark$ & $\checkmark$ & $\times$ & $\checkmark$ & $\checkmark$ \\
        \bottomrule
    \end{tabular*}
\end{table}

\subsection{Supported 4D Tasks}
\label{sec:tasks}

We introduce CoScene4D, a comprehensive synthetic benchmark for temporally consistent, object-centric 4D understanding in dynamic urban environments. 
Existing 4D datasets typically focus on individual aspects of scene understanding—such as dense geometry, persistent object tracking, or inter-object relationships—but rarely provide these forms of supervision within a unified framework while maintaining metric accuracy in complex, dynamic settings. 
To address this limitation, CoScene4D leverages the high-fidelity CARLA simulator to generate large-scale urban scenarios containing both static infrastructure and dynamic agents. 
The benchmark provides spatially and temporally aligned, sensor-realistic annotations for every visible object, including metric depth maps, surface normals, instance-level segmentation masks, watertight meshes, accurate 6-DoF poses, and temporally persistent object identifiers.
By integrating dense object geometry, persistent identities, metric spatial states, inter-object relationships, and object-level motion into a single controllable and photorealistic environment, CoScene4D establishes a unified testbed for comprehensive 4D scene understanding.

With its unified ground-truth annotations spanning geometry, semantics, identity, relationships, and motion, CoScene4D enables comprehensive supervision and evaluation across multiple dimensions of dynamic scene perception. The current benchmark supports four core tasks:

\paragraph{4D Open-Vocabulary Scene Understanding.}
This task leverages instance segmentation, semantic labels, and persistent IDs to evaluate open-vocabulary recognition, segmentation, and temporal association, with an emphasis on semantic generalization and identity consistency.

\paragraph{Dynamic Object-Level Geometric Reconstruction.}
Using watertight meshes, metric depth, and surface normals, this task evaluates the reconstruction of complete object-level 3D geometry from videos under object motion, camera movement, and occlusion.

\paragraph{Temporal 6-DoF Pose Estimation and Tracking.}
Based on frame-wise poses, persistent IDs, and motion trajectories, this task assesses continuous 6-DoF object localization and tracking in terms of pose accuracy, temporal consistency, and identity preservation.

\paragraph{Structured Scene Graph Generation.}
Leveraging holistic scene annotations and inter-object relationships, this task evaluates the inference of spatial and functional relations among entities to construct interpretable scene graphs for high-level reasoning and planning.

\subsection{Data Generation and Annotation}
\label{sec:data_generation}

CoScene4D is generated from CARLA dynamic environments
containing vehicles, pedestrians, and cyclists. Scenes are sampled from five CARLA towns under
diverse traffic densities, actor configurations, motion patterns,
weather conditions, and illumination settings.

Synchronized cameras capture RGB images, metric depth maps,
instance segmentation, and semantic segmentation. Each frame is
also associated with camera intrinsics and poses, persistent actor
identities, object poses, physical dimensions, semantic categories,
and visibility information. CARLA actor IDs are retained throughout
each sequence to establish temporally consistent object tracks.

For the semantic-region-conditioned relation modeling used by CoMO4D,
local region information is derived from the same processed depth,
semantic labels, instance masks, and camera parameters. Points belonging
to semantically meaningful extended regions are back-projected into the
camera coordinate system and sampled in the neighborhood of each dynamic
object to construct local region tokens for dynamic--static cross-attention.

The collected observations are organized into fixed-length video
clips. All clips originating from the same physical scene are
assigned to the same dataset split, preventing temporal overlap and
scene-level leakage. Under the primary monocular protocol, one RGB
stream is used as the raw input, while the corresponding depth, masks,
Track IDs, and camera parameters are supplied as standardized
preprocessing outputs. Instance-aligned depth pixels from the remaining
synchronized viewpoints are back-projected into
3D space and transformed into a shared coordinate system to
construct dense object-level geometric references.

\subsection{Dataset Statistics}
\label{sec:dataset_statistics}

CoScene4D contains 50 dynamic scenes and 8,850 valid
clips. It covers five CARLA towns, more than ten weather and
illumination conditions, three object groups, and approximately
2,000 scene-unique actor tracks. The main dataset statistics are
summarized in Table~\ref{tab:dataset_statistics}.

\begin{table}[t]
    \caption{CoScene4D dataset statistics.}
    \label{tab:dataset_statistics}
    \centering
    \small
    \setlength{\tabcolsep}{6pt}
    \renewcommand{\arraystretch}{1.05}
    \begin{tabular}{@{}lr@{}}
        \toprule
        \textbf{Item} & \textbf{CoScene4D} \\
        \midrule
        Dynamic scenes
        & 50 \\

        Benchmark clips
        & 8,850 \\

        RGB-D view-frame observations
        & 50,400 \\

        CARLA towns
        & 5 \\

        Weather / illumination conditions
        & $10+$ \\

        Object groups
        & 3 \\

        Scene-unique actor tracks
        & $\approx 2{,}000$ \\

        Frames per scene
        & 16 \\

        Synchronized viewpoints
        & 63 \\

        Clip length / stride
        & 8 / 4 \\
        \bottomrule
    \end{tabular}
\end{table}

The scene-disjoint 80/10/10 split contains 40 training scenes,
5 validation scenes, and 5 test scenes, corresponding to 7,080, 885,
and 885 clips, respectively.
Dedicated subsets are additionally constructed according to
occlusion severity, motion magnitude, and scene density.
A cross-town protocol holds out an unseen CARLA town to evaluate
generalization to new scene layouts.

\subsection{CoScene4D Evaluation}
\label{sec:coscene4d_evaluation}

CoScene4D evaluates object layout, orientation, physical scale,
intra-frame spatial relations, and motion using the five pose-related
metrics in Table~\ref{tab:evaluation_metrics}, matching the metric set
in the combined pose comparison. Lower values are better for all five
metrics. Among them, Vel measures changes in translation error over
time. Across the full evaluation, foreground-appearance metrics and
qualitative comparisons provide complementary evidence about
reconstructed object geometry.

\begin{table}[t]
    \caption{Five pose-related evaluation metrics used for the three test datasets.}
    \label{tab:evaluation_metrics}
    \centering
    \small
    \setlength{\tabcolsep}{3pt}
    \renewcommand{\arraystretch}{1.05}
    \begin{tabular}{@{}p{0.18\linewidth}p{0.27\linewidth}cp{0.34\linewidth}@{}}
        \toprule
        \textbf{Dimension}
        & \textbf{Metric}
        & \textbf{Unit}
        & \textbf{Target} \\
        \midrule
        Absolute layout
        & Translation Error
        & m
        & Per-object 3D position accuracy \\
        Pose
        & Vehicle Yaw Error
        & $^\circ$
        & $180^\circ$-symmetric heading accuracy \\
        Scale
        & Relative Scale Error
        & --
        & Object length, width, and height \\
        Spatial relation
        & Relative Translation Error
        & m
        & Relative layout in the same frame \\
        Motion
        & Velocity Error
        & m/s
        & Object velocity accuracy \\
        \bottomrule
    \end{tabular}
\end{table}

\paragraph{Translation Error.}
The mean Euclidean distance between the predicted and ground-truth
three-dimensional object translations in the camera coordinate system.

\paragraph{Vehicle Yaw Error.}
Predicted 6D rotations are orthogonalized before yaw is extracted.
For the evaluated vehicle classes, the angular difference from the
reference yaw is folded modulo $180^\circ$ and reported in
$[0,90^\circ]$; this treats a front--rear reversal as equivalent but
does not remove a $90^\circ$ axis error.

\paragraph{Relative Scale Error.}
After aligning dimensions with gravity, the absolute relative errors of
predicted length, width, and height are averaged over the three axes and
valid objects, and reported as a unitless ratio.

\paragraph{Relative Translation Error.}
The mean Euclidean error between predicted and ground-truth pairwise
object displacements within the same frame, excluding self-pairs.

\paragraph{Velocity Error.}
For each Track with at least four valid frames in the common
intersection, observations are ordered by timestamp and split into
earlier and later windows. Let $\overline{\mathbf{e}}_1$ and
$\overline{\mathbf{e}}_2$ be the mean signed translation errors
$\mathbf{t}^{\mathrm{pred}}-\mathbf{t}^{\mathrm{gt}}$ in the two windows,
and let $\overline{t}_1,\overline{t}_2$ be their mean timestamps. The
reported error is
$\|\overline{\mathbf{e}}_2-\overline{\mathbf{e}}_1\|_2/
(\overline{t}_2-\overline{t}_1)$ in meters per second; subtracting the
window means removes a track-wise constant translation bias.

\section{Limitations and Future Work}
\label{sec:limitations_future_work}

CoMO4D currently focuses on reconstructing dynamic rigid objects. Its
shared canonical geometry and rigid frame-wise state are less suitable
for deformable objects such as pedestrians and moving leaves, for which
fine-scale shape changes and motion are not recovered reliably.

Future work will extend the representation to deformable objects and
incorporate scene components that are difficult to isolate as individual
instances, including complete walls and road surfaces. Modeling these
structures together with dynamic objects would move toward a more
complete and coherent 4D reconstruction of the environment.

\end{document}